\documentclass[10pt,letterpaper]{article}

\usepackage[T1]{fontenc}
\usepackage{times}
\usepackage[margin=1in]{geometry}
\usepackage{microtype}
\usepackage{amsmath,amssymb}
\usepackage{graphicx}
\usepackage[table]{xcolor}
\usepackage{array,booktabs,multirow,threeparttable}
\usepackage[font=small,labelfont=bf]{caption}
\usepackage{subcaption}
\usepackage{enumitem}
\usepackage{pifont}
\usepackage{placeins}
\usepackage[numbers,sort&compress]{natbib}
\usepackage[hidelinks]{hyperref}
\usepackage{doi}

\newcommand{\PaperTitle}{%
  SAMCAD: Text-guided understanding of CAD Drawings\texorpdfstring{\\}{ }%
  across raster and vector modalities}
\hypersetup{
  pdftitle={\PaperTitle},
  pdfauthor={Zhengjie Liu, Jianing Zhang, Li Wang, Jie Wang, Tianxiao Cheng, Ruifeng Luo, Xianzhong Zhao}
}

\title{\PaperTitle}
\author{%
  {\bfseries
    Zhengjie~Liu\textsuperscript{1,2},\enspace Jianing~Zhang\textsuperscript{1,2},\enspace
    Li~Wang\textsuperscript{1},\enspace Jie~Wang\textsuperscript{3}\\[0.2em]
    Tianxiao~Cheng\textsuperscript{3},\enspace Ruifeng~Luo\textsuperscript{3,*},\enspace
    Xianzhong~Zhao\textsuperscript{1,4,*}}\\[6pt]
  \textsuperscript{1}Tongji University\qquad
  \textsuperscript{2}Shanghai Innovation Institute\\[2pt]
  \textsuperscript{3}Arcplus ArcTron Data \& Innovation Technology Co., Ltd.\qquad
  \textsuperscript{4}Shanghai Qi Zhi Institute
}
\date{}

\makeatletter
\renewcommand{\@maketitle}{%
  \par
  \begingroup
    \centering
    \setlength{\parskip}{0pt}%
    {\fontsize{16}{20}\selectfont\bfseries\@title\par}%
    \vspace{16pt}%
    {\normalsize\@author\par}%
  \endgroup
  \vspace{22pt plus 2pt minus 2pt}%
}
\renewcommand{\section}{%
  \@startsection{section}{1}{\z@}{-2ex plus -0.5ex minus -0.2ex}%
    {1.5ex plus 0.3ex minus 0.2ex}{\large\bfseries\raggedright}%
}
\renewcommand{\subsection}{%
  \@startsection{subsection}{2}{\z@}{-1.8ex plus -0.5ex minus -0.2ex}%
    {0.8ex plus 0.2ex}{\normalsize\bfseries\raggedright}%
}
\renewcommand{\subsubsection}{%
  \@startsection{subsubsection}{3}{\z@}{-1.5ex plus -0.5ex minus -0.2ex}%
    {0.5ex plus 0.2ex}{\normalsize\bfseries\raggedright}%
}
\makeatother

\renewenvironment{abstract}{%
  {\centering\large\bfseries\abstractname\par}%
  \begin{quote}
}{%
  \end{quote}%
  \vspace{12pt}%
}

\begin{document}
\maketitle
\begingroup
\renewcommand{\thefootnote}{\fnsymbol{footnote}}
\footnotetext[1]{Corresponding authors: Ruifeng Luo
  (\href{mailto:ruifeng_luo@arcplus.com.cn}{\nolinkurl{ruifeng_luo@arcplus.com.cn}})
  and Xianzhong Zhao
  (\href{mailto:x.zhao@tongji.edu.cn}{\nolinkurl{x.zhao@tongji.edu.cn}}).}
\endgroup

\begin{abstract}
% !TEX root = ../main_arxiv.tex
CAD drawing interpretation supports design automation and robotic construction.
Dataset-specific categories limit existing models' recognition coverage and flexibility across engineering tasks.
Text prompts support multi-source learning and task-specific queries from users or large language models (LLMs).
Engineering tasks call for image-level recognition for visual review and vector-level outputs that preserve geometry for computation and drawing modification.
The paper introduces SAMCAD for text-guided instance segmentation of architectural CAD drawings across raster and vector modalities.
A multi-source training scheme is developed to adapt SAM~3 to engineering symbols using low-rank updates and text prompts from heterogeneous datasets.
A vector recognition transfer method is designed for primitive grouping through feature alignment and instance queries shared with the image-level decoder.
Across five open source datasets, SAMCAD outperforms Mask2Former in raster panoptic quality, with gains of up to 15.4\%, and retains comparable recognition after vector transfer.
An application with an LLM agent illustrates SAMCAD's support in drawing question answering and editing.

\par\smallskip
{\small\noindent\textbf{\emph{Keywords}}\enspace
CAD drawings \(\cdot\) text-guided segmentation \(\cdot\) vector graphics
\(\cdot\) multimodal alignment \(\cdot\) foundation models\par}
\end{abstract}

% !TEX root = ../main_arxiv.tex
\section{Introduction}
\label{sec:introduction}

Engineering drawings encode component configurations, geometric relationships, and design intent~\citep{xu2025automaticfloorplan,fan2021floorplancad}, serving as a graphical language for engineers. Component recognition supports design and construction automation. In large language model (LLM) agent workflows, recognized instances provide evidence for drawing review and modification.
For construction robots, identifying target components and their intended locations can support task planning and autonomous on-site operations.
Across these applications, the components of interest and the required drawing operations vary with the task.

Existing methods for recognizing components in CAD drawings fall into two categories: raster-level and vector-level methods. Raster methods recognize semantic regions and recover structured floor plan geometry from pixels~\citep{kalervo2019cubicasa5k,liu2017rastertovector,xing2025comprehensive}. Vector methods use primitive geometry and spatial relationships to assign semantic labels and group primitives into component instances~\citep{fan2021floorplancad,fan2022cadtransformer,wei2025vecformer}. Both generally recognize only predefined categories. Some methods fuse raster and vector features, but typically predict instances in only one output modality~\citep{fan2022cadtransformer,luo2025archcad}.

Training separate models on individual datasets limits the supervision available to each model. Dataset-specific category vocabularies also make it difficult to reuse these models across engineering tasks. Segment Anything Model~3 (SAM~3) is a segmentation foundation model that accepts short text prompts and returns separate masks for matching instances~\citep{carion2025sam3}. A common text-prompt interface makes annotations from different drawing sources usable for shared training. Users specify the required components with task-specific text prompts, which an LLM can also generate from engineering requests.

Text-prompted segmentation has been explored in remote sensing and pathology~\citep{li2025segearthov3,kong2026pathologysam3}. The required output representation also depends on the intended engineering operation. In CAD drawing workflows, recognition must also link image instances to their original vector primitives. Image-level instance masks show component locations and boundaries for visual review. Vector-level recognition identifies each instance's original primitives, retaining their supplied geometry for component extraction and drawing modification without estimating it from pixel boundaries.

This study therefore focuses on text-guided component recognition in both image and native vector modalities. Given a component name, the framework predicts instance masks in the image and identifies the source entities belonging to each instance when native primitives are available. Establishing this capability in engineering drawings presents two challenges.

The first challenge is learning engineering-symbol recognition across drawing datasets with different visual conventions and categories. Engineering drawings represent components using combinations of lines and curves that follow established drafting conventions~\citep{fan2021floorplancad,liu2024sympoint}. This symbolic representation differs from natural imagery. A text-prompt interface alone does not establish the associations between engineering terminology and these graphical symbols.

The second challenge is transferring component recognition to native primitive membership with limited primitive-level instance annotations. These annotations must identify the primitives belonging to each instance. Raster masks locate instances in pixel space, but directly projecting them onto primitives can give inaccurate memberships. Limited vector supervision therefore has to support instance grouping while making use of learned component recognition.

This study proposes SAMCAD, a text-conditioned framework that combines multi-source drawing adaptation with vector recognition transfer. It first learns engineering-symbol recognition through low-rank adaptation of SAM~3 on multi-source image--prompt pairs~\citep{hu2022lora,carion2025sam3}. Expressing each dataset's categories as text prompts allows one model to learn from annotations across datasets with different category vocabularies.
A vector recognition transfer method is further developed at both the feature and instance levels. A feature alignment module is designed to combine dense visual features sampled along each primitive with its geometry and type, aligning image context with native CAD entities. A query-guided vector decoder is developed to predict primitive membership using instance queries shared with the image-level decoder, maintaining correspondence between image-level and vector-level instances. A two-stage training strategy is formulated to separate multi-source drawing adaptation from primitive-membership learning. Freezing the adapted raster model lets limited vector supervision train alignment and instance grouping while retaining recognition learned from multi-source drawing data.

Experiments across five architectural drawing datasets evaluate domain adaptation and multi-source learning for text-guided raster recognition. Comparisons with direct mask projection under identical raster candidates test whether learned primitive membership improves vector-level segmentation. Ablations assess raster adaptation and primitive grouping, while prompt substitutions test sensitivity to component terminology (Section~\ref{sec:experiments}). An application study illustrates how SAMCAD supports drawing question answering and drawing editing in an LLM-agent workflow (Section~\ref{sec:llm-cad-application}).

% !TEX root = ../main_arxiv.tex
\section{Related Work}
\label{sec:related-work}

\subsection{Raster and Vector Approaches to Architectural Drawing Interpretation}

Architectural CAD drawings have two complementary representations: raster images show symbols and surrounding linework, whereas native vector primitives retain individually addressable lines, arcs, and other geometry. Drawing interpretation has developed along image-based and primitive-based routes, with hybrid methods combining both. As reviewed by Xu \textit{et al.}~\citep{xu2025automaticfloorplan}, these approaches support architectural information extraction for building modeling and engineering document digitization.

Deep learning-based segmentation and recognition are mainstream approaches to image-based drawing interpretation~\citep{xu2025automaticfloorplan}. Dodge \textit{et al.}~\citep{dodge2017parsing} combined convolutional wall segmentation with object detection and optical character recognition to recover floor plan information. CubiCasa5K~\citep{kalervo2019cubicasa5k} extended this approach through joint prediction of junctions, room regions, and icons. Knechtel \textit{et al.}~\citep{knechtel2024semantic} combined convolutional features with self-constructing graph networks to capture long-range relationships in floorplan segmentation.
Geometric priors also support image-based recognition. Raster-to-Vector~\citep{liu2017rastertovector} assembled predicted junctions into architectural elements under geometric and topological constraints, while Xing \textit{et al.}~\citep{xing2025comprehensive} used a sparse point-set representation to predict architectural geometry.

Primitive-based methods assign semantic labels and instance membership to existing drawing primitives, a task commonly termed panoptic symbol spotting. FloorPlanCAD~\citep{fan2021floorplancad} introduced line-grained annotations and a baseline combining image features with graph-based primitive relationships. GAT-CADNet~\citep{zheng2022gatcadnet} modeled spatial relations between primitives and predicted their grouping into symbol instances. CADTransformer~\citep{fan2022cadtransformer} combined spatially corresponding raster features with neighborhood-aware attention to infer primitive categories and instance associations.
Subsequent work examined how primitive representations affect recognition. SymPoint~\citep{liu2024sympoint} represented CAD entities as locally connected points for semantic labeling and instance grouping, while VecFormer~\citep{wei2025vecformer} used a line-based representation to retain geometric continuity. ArchCAD~\citep{luo2025archcad} expanded annotated drawing data and introduced the Dual-Pathway Symbol Spotter (DPSS), which adaptively fused primitive and image features. SegCAD~\citep{liu2027segcad} encoded heterogeneous CAD entities as point clouds for vector-level panoptic symbol spotting.

Textual annotations provide additional semantic evidence. Liu \textit{et al.}~\citep{liu2025textenhanced} jointly modeled graphical and textual CAD entities using type-aware attention. TextCAD~\citep{gong2026textcad} encoded annotation types and attributes and aligned their semantics with graphical primitives. Xing \textit{et al.}~\citep{xing2026multimodalspotting} integrated raster evidence, vector geometry, and textual annotations for symbol spotting on predefined and predicted vector primitives.

Despite advances in image-level and vector-level recognition, the drawing-recognition methods reviewed above remain limited to dataset-specific predefined categories. Although several drawing datasets are available, few studies combine their heterogeneous annotations to train a stronger recognition model.

\subsection{Open-Vocabulary Segmentation and Vision Foundation Models}

Open-vocabulary segmentation uses language to specify target categories and aims to extend recognition beyond a fixed training vocabulary. For engineering applications, its practical value is a shared interface through which different tasks can request different components. Organizing training examples as image--prompt pairs also supports learning across datasets with different category vocabularies. This allows a shared model to learn from diverse examples and serve different tasks.

Vision--language learning provides the semantic basis for this interface. CLIP~\citep{radford2021clip} aligned image and text representations through large-scale contrastive pretraining. MaskCLIP~\citep{zhou2022maskclip} used pretrained CLIP features for dense semantic prediction without segmentation-specific fine-tuning, while OVSeg~\citep{liang2023open} adapted CLIP to masked regions using mask--text pairs and mask prompt tuning. CAT-Seg~\citep{cho2024catseg} aggregated image--text matching costs, and SED~\citep{xie2024sed} combined hierarchical cost maps with gradual spatial feature fusion for open-vocabulary semantic segmentation. These methods connect language descriptions to image regions by transferring image-level semantic representations to dense prediction.

Promptable segmentation addresses the complementary problem of locating objects and delineating their boundaries. SAM~\citep{kirillov2023sam} predicted object masks from spatial prompts such as points and bounding boxes. SAM~2~\citep{ravi2024sam2} extended prompted segmentation to video through streaming memory while retaining image segmentation capabilities. These interfaces let users indicate a target spatially, but do not by themselves provide concept-based discovery of all matching objects.

Unified segmentation models examined how to combine these capabilities in a common architecture. OMG-Seg~\citep{li2024omgseg} supported open-vocabulary and interactive segmentation alongside image and video segmentation tasks through a shared encoder--decoder with task-specific queries and outputs. Such designs connect semantic and spatial interfaces while enabling reuse across segmentation tasks.
SAM~3~\citep{carion2025sam3} brought semantic specification and instance discovery together through Promptable Concept Segmentation. A short noun phrase, an image exemplar, or their combination specifies the target concept, and the model predicts separate masks for matching instances. For a component inventory, this changes the interaction from indicating each object individually to requesting a component type. This interface suits drawings with repeated symbols across a sheet.

Despite these capabilities, training on general-purpose image datasets does not ensure alignment between engineering concepts and their graphical symbols. Drawing-specific adaptation is therefore needed to learn these visual and linguistic associations.

\subsection{Domain Adaptation of Foundation Models in Engineering}

Engineering applications of foundation models address both specialized visual evidence and task-specific output requirements. Adaptation strategies include parameter-efficient fine-tuning, automatic prompt generation, and integration with geometric data. LoRA~\citep{hu2022lora}, for example, learns low-rank updates while freezing pretrained weights.
For infrastructure inspection, Ye \textit{et al.}~\citep{ye2024sambased} adapted SAM with LoRA for masonry damage instance segmentation and automated inference through a replacement decoder or a learned prompt generator. CrackSAM~\citep{ge2024cracksam} investigated adapters and low-rank updates for crack segmentation in civil infrastructure imagery. SepSAM~\citep{zhou2025sepsam} combined a crack detector with a frozen SAM and iteratively refined prompts to correct segmentation errors. FESS-SAM~\citep{wu2025fesssam} coupled iterative mask extraction with image-feature classification to assign tunnel-component semantics.

Remote sensing studies investigate automatic prompting and language-based category specification. RSPrompter~\citep{chen2024rsprompter} learned automatic prompts for SAM-based instance segmentation, while SegEarth-OV~\citep{li2025segearthov} improved spatial features and reduced global CLIP bias for open-vocabulary semantic segmentation. The former automates spatial prompting for category-aware predictions, whereas the latter uses language to specify segmentation categories.
Recent work has extended these strategies to SAM~3. SegEarth-OV3~\citep{li2025segearthov3} combined semantic and instance predictions without training, using presence scores to suppress absent categories. ProC-SAM3~\citep{song2026procsam3} used category-specific prompt pools and calibrated response fusion, while PEP-SAM~\citep{wang2026pepsam} investigated parameter-efficient, prompt-free adaptation.

Language-guided engineering perception also includes visual question answering and referring expression segmentation for construction safety analysis, and prompt-guided open-vocabulary detection of industrial assets~\citep{tran2025vqarescon,kamali2026trainingfree}. These applications primarily concern objects in scene imagery.

Other studies connect image segmentation with geometric representations. FloorSAM~\citep{ye2025floorsam} segmented rooms in density maps derived from LiDAR data and combined the masks with point clouds to recover regularized floor plan contours and topology. PlaneSAM~\citep{deng2025multimodal} fused RGB and depth evidence for plane instance segmentation. Kamari and Ham~\citep{kamari2025advancing3d} transferred open-vocabulary image predictions to point clouds for construction-site segmentation. Open3DIS~\citep{nguyen2024open3dis} used 2D masks to guide instance proposals in point clouds for open-vocabulary 3D scene understanding.

CAD drawings contain both image and vector representations, and downstream tasks may require visual recognition together with access to source primitives. As discussed in Section~\ref{sec:introduction}, drawing understanding therefore calls for text-guided recognition in both modalities. Fine-tuning can address domain transfer, but the reviewed studies do not jointly establish this capability at both image and vector levels. SAMCAD addresses this gap by coupling multi-source, text-conditioned drawing recognition with learned grouping of native CAD entities, transferring both dense visual features and instance queries from the adapted raster model.

% !TEX root = ../main_arxiv.tex
\section{Method}
\label{sec:method}
\label{sec:method-overview}

SAMCAD retrieves component instances from architectural drawings using a text concept, such as ``door'', ``window'', or an equipment name. Given a raster image, the raster branch returns instance masks, bounding boxes, and confidence scores. When native CAD entities are available, SAMCAD also identifies the original primitives belonging to each instance. Here, a primitive is an original CAD entity, and a vector-level mask identifies the primitives belonging to an instance. For the text prompt ``door'', this means associating each detected door with its constituent lines and swing arcs, so that the result can be selected and inspected in the source drawing.

SAMCAD transfers drawing recognition learned in the image domain to instance grouping in the vector domain. Raster supervision supports learning across drawing sources, whereas primitive-level instance annotations are available for only a subset of these sources. SAMCAD therefore reuses the adapted image model at two levels: its dense features provide visual context for individual primitives, and its instance queries provide candidate-object representations for grouping them. Vector supervision thus focuses on primitive membership while retaining recognition learned from raster data.

For vector extraction, let \(I\) denote a drawing rendering, \(\mathcal{V}=\{v_j\}_{j=1}^{N}\) its spatially aligned native vector primitives, and \(t\) the requested concept. The output is
\begin{equation}
\mathcal{F}(I,\mathcal{V},t)
=\{(s_k,b_k,\mathcal{S}_k)\}_{k=1}^{K_t},
\qquad
\mathcal{S}_k\subseteq\{\operatorname{id}(v_j)\}_{j=1}^{N}.
\label{eq:overall-output}
\end{equation}
In Eq.~\eqref{eq:overall-output}, \(K_t\) is the number of retained instances, \(s_k\) is an instance confidence, \(b_k\) is a bounding box, and \(\mathcal{S}_k\) contains the identifiers of its constituent primitives. The image-only interface returns raster masks in place of primitive sets. Vector extraction requires both the native vector primitives and their aligned rendering; neither interface requires user-provided points or boxes. Returning source identifiers preserves the supplied line and curve geometry for subsequent CAD operations.

\begin{figure}[t]
    \centering
    \includegraphics[width=0.82\linewidth]{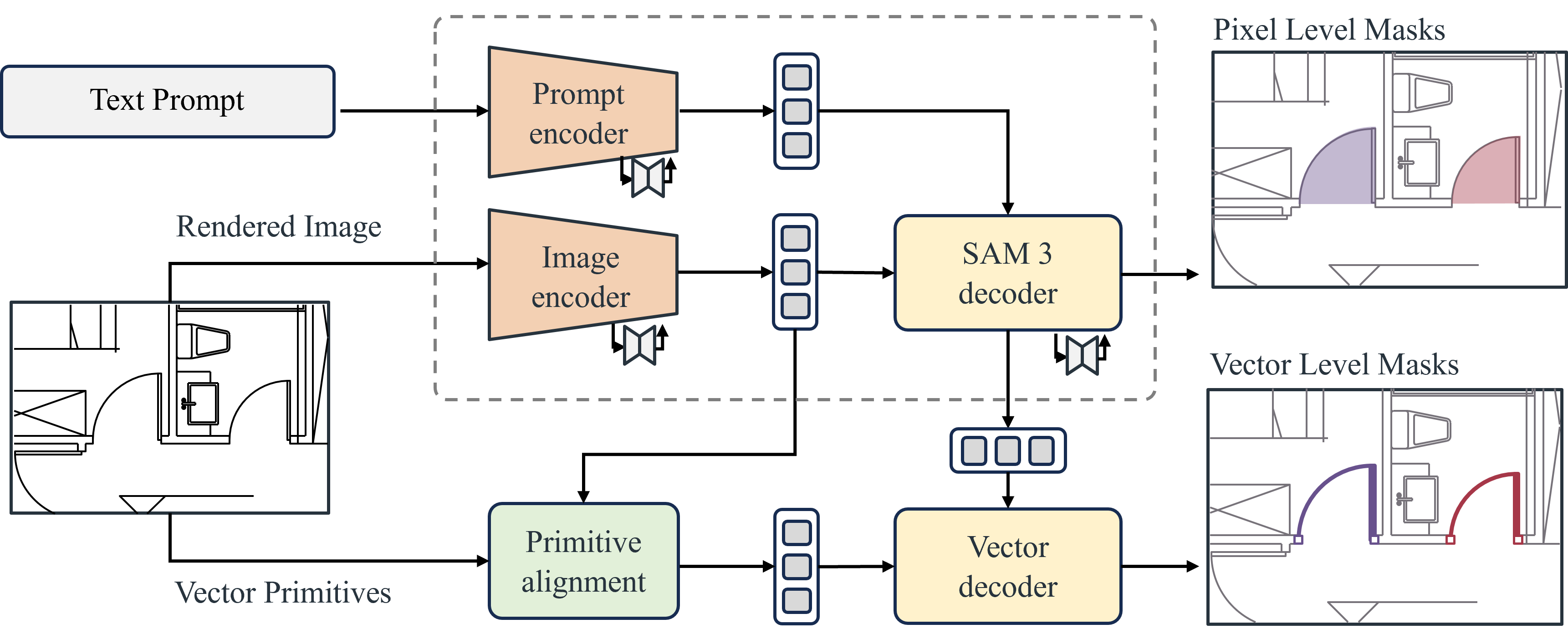}
    \caption{Overview of the SAMCAD architecture.}
    \label{fig:samcad-overview}
\end{figure}

Figure~\ref{fig:samcad-overview} summarizes how SAMCAD connects multi-source drawing adaptation with native-entity grouping. LoRA adaptation learns associations between engineering concepts and drawing symbols. Multimodal primitive alignment transfers dense visual context to individual CAD entities, and query-guided vector-level instance segmentation transfers instance-specific information to primitive membership prediction. Together, these modules associate each raster candidate with its constituent source primitives.

\subsection{LoRA Adaptation}
\label{sec:samcad-adaptation}

The raster component must associate engineering terminology with graphical conventions that differ from natural-image appearance. A door symbol, for example, conveys its meaning through the arrangement of strokes and an arc rather than through the texture of a physical door. Parameter-efficient SAM adaptation~\citep{ye2024sambased,ge2024cracksam} has been explored for structural damage and crack segmentation. We adapt SAM~3~\citep{carion2025sam3} to drawing-specific associations using low-rank adaptation (LoRA)~\citep{hu2022lora}, which limits the trainable parameters while retaining the pretrained weights. The adapted model forms the raster branch of SAMCAD.

SAM~3 provides the recognition and segmentation interface used by both output branches. Its image and text encoders represent the drawing and the requested concept, and a detector encoder integrates these representations. A raster decoder produces instance queries, each representing a candidate object matching the concept. Prediction heads estimate instance confidence and location, while a mask decoder produces raster masks. The vector branch takes a dense spatial feature map from the adapted image backbone and final-layer instance queries from the raster decoder to transfer recognition to native vector primitives.

Adaptation covers three functional parts: visual encoding, text encoding, and instance prediction. Visual adapters address drawing appearance, text adapters allow the concept representation to adjust to engineering vocabulary, and prediction adapters adjust instance localization and segmentation. The prediction part includes the detector encoder, raster decoder, scoring head, and mask decoder. Selected attention and feed-forward projections receive adapters; within the text encoder, adaptation is restricted to the query, value, and output attention projections.

Each adapted projection computes \(y=W_0x+(\alpha/r)BAx\), where \(W_0\) remains fixed and the trainable matrices \(A\) and \(B\) have an intermediate dimension \(r\). The scale \(\alpha/r\) controls the low-rank update. Initializing \(B\) to zero retains the pretrained mapping at the start of adaptation. The adapted model supplies dense features \(F\), final-layer queries \(q_i\), confidence scores \(s_i\), boxes \(\hat b_i\), and raster-mask logits \(\hat M_i\) for \(Q\) candidate instances.

\subsection{Multimodal Primitive Alignment}
\label{sec:primitive-representation}

Primitive alignment transfers the image model's feature-encoding capacity to CAD entities. An isolated line or arc often has little semantic meaning without its surrounding symbol and drawing context. Dense image features provide this context, but they are indexed by raster locations rather than by native vector primitives. The alignment module maps sampled visual features to each primitive and combines them with its geometric attributes, producing one feature vector, or token, per original primitive.

The design draws on multimodal primitive encoding in DPSS~\citep{luo2025archcad} and the treatment of heterogeneous CAD geometry in SegCAD~\citep{liu2027segcad}. We transfer features from the adapted image backbone along each primitive. CAD entities vary in shape and extent: a short segment, a long polyline, and a curved swing arc occupy different regions of a drawing. A single sampling location can miss this variation, so we sample along each primitive.

\begin{figure}[t]
    \centering
    \includegraphics[width=\linewidth]{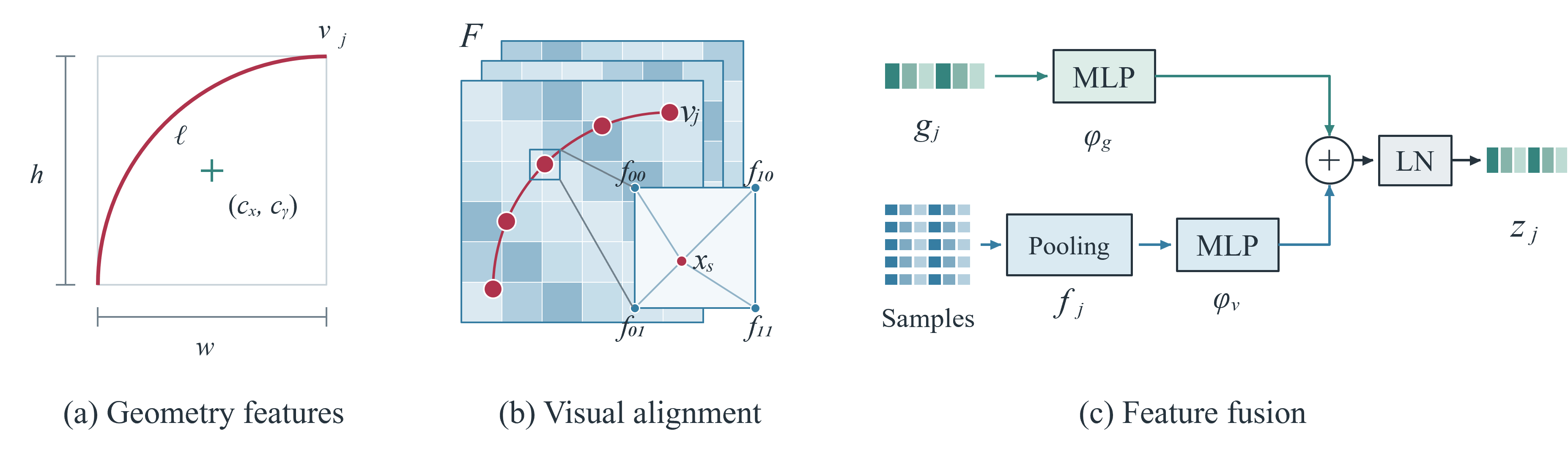}
    \caption{Multimodal primitive alignment using geometric descriptors and sampled image features.}
    \label{fig:primitive-alignment}
\end{figure}

Figure~\ref{fig:primitive-alignment} illustrates how primitive geometry is combined with visual features sampled from the image-backbone feature map \(F\in\mathbb{R}^{H\times W\times C}\). A known coordinate transformation maps native geometry to this grid, accounting for image resizing and padding. Sampling points are placed at equal arc-length intervals along each primitive's centerline, following its supplied line, polyline, or curve geometry. At each mapped position, bilinear interpolation computes a feature vector from the four neighboring grid locations across all channels. Samples outside valid image content are excluded.

Visual and geometric evidence are combined into a fixed-dimensional primitive token:
\begin{equation}
\begin{aligned}
f_j &=
\operatorname{Pool}_{\mathrm{mean,max}}
\{\operatorname{Bilinear}(F,x):x\in\Omega_j\},\\
z_j &= \operatorname{LN}\!\left(
\phi_v(f_j)+\phi_g([g_j\Vert e_j^{\mathrm{type}}])
\right).
\end{aligned}
\label{eq:primitive-fusion}
\end{equation}
In Eq.~\eqref{eq:primitive-fusion}, \(\Omega_j\) is the set of valid sampling positions for \(v_j\), and pooling concatenates channel-wise means and maxima. Mean pooling summarizes evidence across the primitive, while max pooling retains strong local responses that averaging may dilute. The multilayer perceptrons \(\phi_v\) and \(\phi_g\) map both sources to a common dimension \(d\); \(\Vert\) denotes concatenation and \(\operatorname{LN}\) denotes layer normalization.

The geometric descriptor \(g_j\) supplies information that raster features may represent only approximately: normalized bounding-box center and extent, log-length of the sampled support, direction and its validity, and closure. Straight-line direction is encoded independently of endpoint order, and the learned type embedding \(e_j^{\mathrm{type}}\) distinguishes supported primitive types. Their fusion with visual features is illustrated in Fig.~\ref{fig:primitive-alignment}(c). Sampling computes the primitive token \(z_j\) while retaining its link to the original primitive and geometry.

\subsection{Query-Guided Vector-Level Instance Segmentation}
\label{sec:query-primitive-decoding}

The vector decoder reuses the raster branch's instance queries. Recognizing door primitives alone is insufficient: vector extraction must assign them to individual door instances. A final-layer raster query already represents a particular candidate object conditioned on the requested concept. Reusing this query gives vector grouping an instance-specific starting point and maintains correspondence between the two output domains.

\begin{figure}[t]
    \centering
    \includegraphics[width=0.78\linewidth]{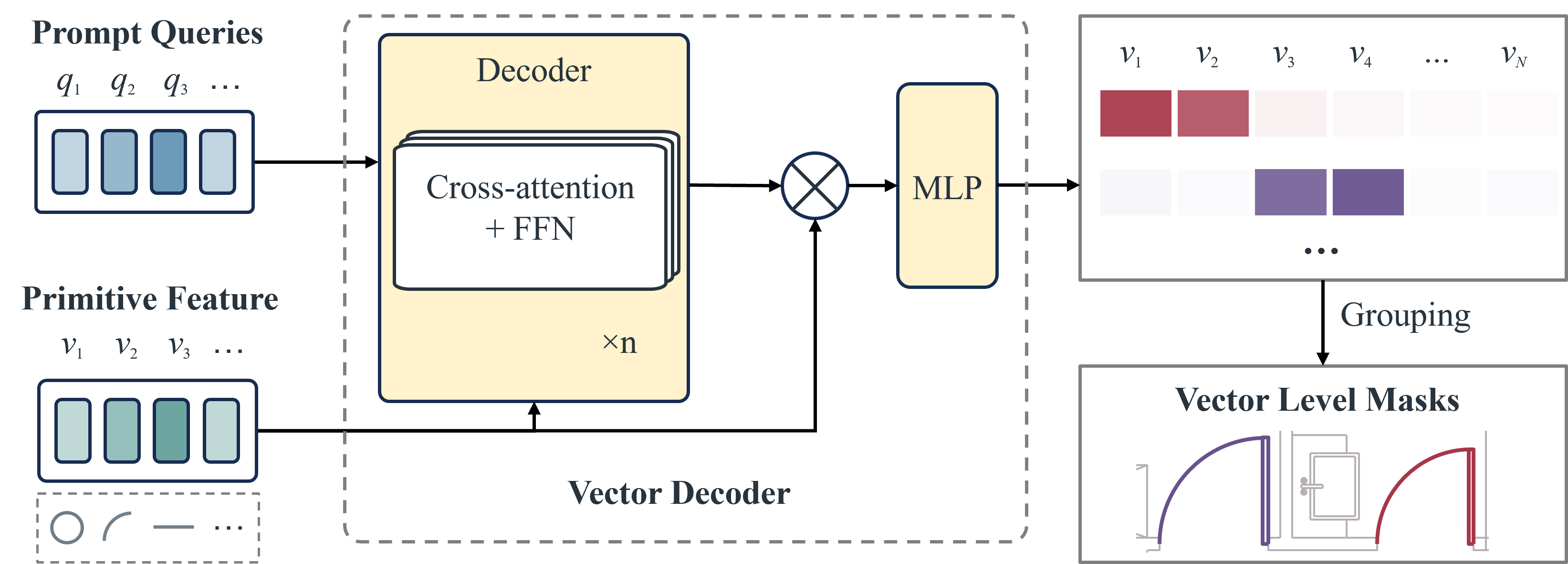}
    \caption{Query-guided instance grouping of native CAD entities.}
    \label{fig:vector-decoding}
\end{figure}

Figure~\ref{fig:vector-decoding} illustrates the interaction between raster instance queries and aligned primitive tokens. A learned projection maps each raster query \(q_i\) to an initial vector query \(u_i^{(0)}\). A stack of \(L\) cross-attention layers then refines it using the primitive tokens \(Z=\{z_j\}_{j=1}^{N}\) as keys and values. Each layer aggregates primitive evidence and applies a feed-forward network to update the query, producing the refined instance representation \(u_i^{(L)}\) after the final layer. The primitive tokens remain fixed throughout this refinement, preserving one memory entry per source primitive.

Cross-attention weights each primitive's contribution to a candidate instance by its feature compatibility with the query. For one attention head at layer \(\ell\), the weights are
\begin{equation}
A_{ij}^{(\ell)}
=\operatorname{softmax}_{j}\!\left(
\frac{\langle\widetilde u_i^{(\ell-1)},\widetilde z_j^{(\ell)}\rangle}{\sqrt{d_h}}
\right).
\label{eq:primitive-attention}
\end{equation}
Here, the tildes denote learned projections of normalized query and primitive features, and \(d_h\) is the head dimension. Equation~\eqref{eq:primitive-attention} normalizes feature compatibility over the valid primitives for each query. The resulting weights aggregate projected primitive features, and a feed-forward update with learned residual scales produces the refined query. Invalid primitives are excluded from attention. Repeating this process allows each raster query to incorporate vector-level evidence about its candidate instance.

The membership head linearly projects the refined query and each primitive token, then applies a scaled dot product, a learned bias, and a sigmoid to predict instance membership:
\begin{equation}
P_{ij}=\sigma\!\left(
\frac{\langle\psi_q(u_i^{(L)}),\psi_z(z_j)\rangle}{\sqrt{d}}
+b
\right).
\label{eq:primitive-membership}
\end{equation}
In Eq.~\eqref{eq:primitive-membership}, \(\psi_q\) and \(\psi_z\) are linear projections into a shared \(d\)-dimensional space, \(b\) is a learned bias, and \(\sigma\) is the sigmoid. The projected feature similarity determines the probability that primitive \(j\) belongs to the instance represented by query \(i\).

Each row of \(P\in[0,1]^{Q\times N}\) is a vector-level mask: its entries indicate whether each original primitive belongs to the candidate object, as shown in Fig.~\ref{fig:vector-decoding}. Thresholding at \(\tau_{\mathrm{vec}}\) selects the corresponding primitive identifiers. Independent sigmoid probabilities permit an instance to contain multiple primitives and allow unrelated primitives to remain unselected. Each candidate retains its raster confidence \(s_i\) and box \(\hat b_i\), linking primitive membership to the same instance hypothesis used for image segmentation.

Final assembly consolidates duplicate candidates before returning the primitive sets in Eq.~\eqref{eq:overall-output}. Candidates are filtered by confidence and maximum count, then grouped by box intersection over union (IoU). Within each group, membership logits and boxes are averaged using normalized positive-clamped detection logits as weights; the leading candidate supplies the retained confidence. Membership thresholding produces the primitive set, and empty sets are discarded. Overlapping membership is permitted by default; optional exclusive assignment selects the instance with the highest confidence-weighted membership for each primitive.

The resulting groups support direct selection of existing CAD content. For the door example, one group can contain both straight segments and swing arcs despite their different geometry. The vector branch cannot introduce an instance missed by the raster detector, split a supplied primitive, or reconstruct missing geometry.

\subsection{Two-Stage Training}
\label{sec:joint-training}
\label{sec:primitive-supervision}

Training separates drawing recognition from its transfer to native vector primitives because the two tasks have different annotation requirements. The first stage learns concept-conditioned recognition from raster annotations across drawing sources. The second uses the subset with primitive-level labels to learn alignment and primitive membership. Freezing the adapted raster model in the second stage keeps the learned recognition interface fixed while the vector modules learn to use it.

Let \(\theta_{\mathrm{LoRA}}\) denote the raster adapters and \(\theta_{\mathrm{vec}}\) the alignment and vector-decoding parameters. The two stages optimize
\begin{equation}
\begin{aligned}
\theta_{\mathrm{LoRA}}^\star
&=\arg\min_{\theta_{\mathrm{LoRA}}}
\mathcal{L}_{\mathrm{pix}}(\theta_{\mathrm{LoRA}}),\\
\theta_{\mathrm{vec}}^\star
&=\arg\min_{\theta_{\mathrm{vec}}}
\mathcal{L}_{\mathrm{vec}}
(\theta_{\mathrm{vec}};\theta_{\mathrm{LoRA}}^\star).
\end{aligned}
\label{eq:joint-loss}
\end{equation}
Equation~\eqref{eq:joint-loss} describes sequential optimization. The pretrained backbone weights remain fixed in both stages, and the trained LoRA parameters are also frozen in the second. Raster features and predictions are detached during vector training, so gradients update only \(\theta_{\mathrm{vec}}\).

In the first stage, each image--prompt pair uses a category name as the text prompt and includes all annotated instances matching that concept. Following the SAM~3~\citep{carion2025sam3} loss formulation, the raster loss \(\mathcal{L}_{\mathrm{pix}}\) combines instance classification, concept presence, box localization, and mask supervision. These terms respectively supervise candidate validity, whether the requested concept occurs, instance position, and pixel membership. Box localization uses coordinate distance and generalized IoU~\citep{rezatofighi2019giou}, while mask supervision uses focal and Dice losses.

In the second stage, original primitive identifiers define the binary membership targets. Hungarian matching associates candidate queries with annotated instances using classification logits, box distance, and generalized IoU~\citep{carion2020detr}. Matching uses the frozen raster predictions, maintaining the association between a candidate and its vector target. Only matches above a minimum box-IoU threshold and with valid positive primitive support receive positive supervision. Low-quality matches are ignored to avoid supervising primitive assignments with unreliable correspondences.

The vector objective is \(\mathcal{L}_{\mathrm{vec}}=\lambda_b\overline{\mathcal{L}}_{\mathrm{BCE}}+\lambda_d\overline{\mathcal{L}}_{\mathrm{Dice}}+\lambda_e\overline{\mathcal{L}}_{\mathrm{empty}}\), where the coefficients weight the supervision terms. Balanced binary cross-entropy (BCE) averages member and non-member primitives separately because most primitives in a drawing do not belong to a given instance. Dice loss supervises the group as a whole, weighting primitives by the logarithm of one plus their supplied length. Logarithmic weighting accounts for geometric extent while limiting the influence of very long primitives; lengths use a consistent source coordinate unit and do not depend on feature-sampling density.

Positive losses are averaged over accepted matches. Empty-instance BCE suppresses spurious selections from eligible unmatched background queries and is applied only to exhaustively annotated samples. Unknown memberships are excluded, and rejected matches are not relabeled as background. These rules distinguish absent primitives from missing supervision, allowing the vector modules to learn from the available annotations without treating unlabeled drawing content as a negative target.

% !TEX root = ../main_arxiv.tex

\providecommand{\ExpFigure}[2]{%
  \IfFileExists{#1}{\includegraphics[width=\textwidth]{#1}}{%
    \fbox{\parbox[c][0.12\textheight][c]{0.92\textwidth}{\centering\small #2}}}%
}

\FloatBarrier
\section{Experiments}
\label{sec:experiments}

The experiments examine whether SAMCAD can recognize text-specified components across architectural drawing sources and associate these instances with their original CAD entities. Raster comparisons evaluate domain adaptation and multi-source training; vector comparisons test the benefit of learning primitive membership. Ablations examine data scale, adaptation capacity, primitive sampling, decoder depth, and sensitivity to prompt wording. Qualitative examples connect these measurements to component extraction in CAD drawings.

\subsection{Datasets and Evaluation Protocol}
\label{sec:experimental_setup}

\paragraph{Datasets.}
We screened public datasets to evaluate component recognition across architectural drawing styles and annotation vocabularies. Selection required architectural drawing content and annotations suitable for instance evaluation, while excluding derivative collections that reused the same underlying drawings. We retained five datasets for raster evaluation: ArchCAD~\citep{luo2025archcad}, FloorPlanCAD~\citep{fan2021floorplancad}, CubiCasa5K~\citep{kalervo2019cubicasa5k}, CVC-FP~\citep{delasheras2015cvcfp}, and MLStructFP~\citep{pizarro2023large}. ArchCAD and FloorPlanCAD also provide original primitives and instance-membership labels for vector-level evaluation.

\begin{figure}[!htbp]
\centering
\includegraphics[width=\textwidth]{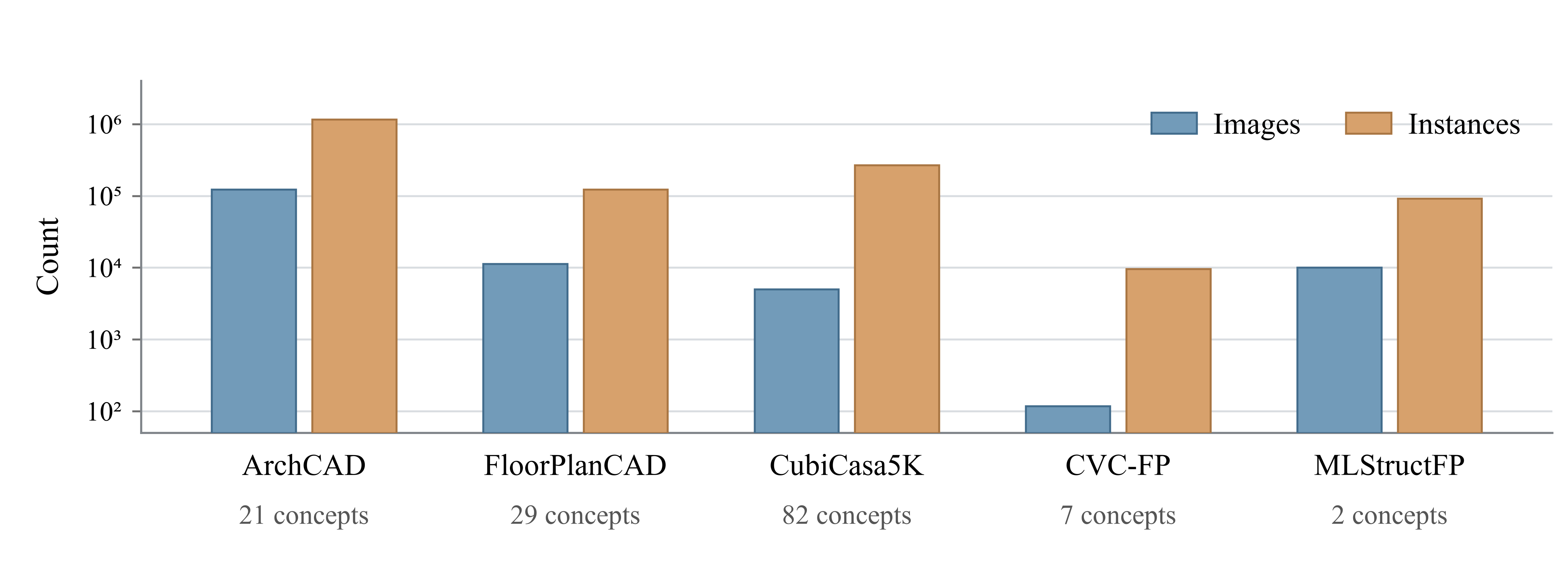}
\caption{Image counts, instance counts, and concept coverage of five CAD drawing datasets.}
\label{fig:dataset_overview}
\end{figure}

Preprocessing included cropping large images and removing samples without target instances or with extreme aspect ratios. For datasets with vector-level annotations, each raster instance mask was obtained by rasterizing the convex hull of its annotated primitives. Figure~\ref{fig:dataset_overview} reports image counts, instance counts, and concept coverage after preprocessing for all five datasets. MLStructFP counts refer to image crops and their annotations across the COCO training and validation partitions.
Category names were converted to text prompts, with all annotated instances of the requested category forming the corresponding target. Training followed each dataset's original training split, and all comparisons used the same evaluation partition and category mapping within each dataset. Single-source adaptation used one source; multi-source adaptation combined the training partitions of all five. Each source was evaluated separately.

\paragraph{Metrics.}
We evaluate instance masks in both representations: a raster mask specifies object pixels, whereas a vector-level mask specifies the original primitives belonging to an object. Panoptic quality (PQ)~\citep{kirillov2019panoptic} combines recognition quality (RQ) and segmentation quality (SQ). RQ, equivalent to instance F1, measures the balance between correctly identified, missed, and spurious instances; SQ measures overlap for correctly matched instances. Precision and recall separately quantify false detections and omissions, which affect component inventories in different ways.

The metric definitions are shared across the two representations; their overlap calculation differs. Raster IoU uses pixel intersection and union. Following FloorPlanCAD~\citep{fan2021floorplancad}, vector-level IoU uses logarithmically weighted primitive lengths:
\begin{equation}
\operatorname{IoU}_{\mathrm{vec}}(S_p,S_g)
=\frac{\sum_{j\in S_p\cap S_g}w_j}{\sum_{j\in S_p\cup S_g}w_j},
\qquad w_j=\log(1+\ell_j),
\label{eq:vector_evaluation_iou}
\end{equation}
where $S_p$ and $S_g$ are predicted and reference primitive-index sets, and $\ell_j$ is the primitive length in a consistent coordinate unit. Equation~\eqref{eq:vector_evaluation_iou} accounts for geometric extent while limiting the influence of very long primitives. Unknown memberships are excluded from the evaluable support.

Predictions and references of the same category are matched one-to-one at IoU $\geq 0.5$. Let $N_{\mathrm{TP}}$, $N_{\mathrm{FP}}$, and $N_{\mathrm{FN}}$ denote matched pairs, unmatched predictions, and unmatched references. The reported measures are
\begin{equation}
\begin{aligned}
\mathrm{P}&=\frac{N_{\mathrm{TP}}}{N_{\mathrm{TP}}+N_{\mathrm{FP}}},
&\mathrm{R}&=\frac{N_{\mathrm{TP}}}{N_{\mathrm{TP}}+N_{\mathrm{FN}}},\\
\mathrm{RQ}&=\frac{2N_{\mathrm{TP}}}{2N_{\mathrm{TP}}+N_{\mathrm{FP}}+N_{\mathrm{FN}}},
&\mathrm{SQ}&=\frac{\sum_{(p,g)\in\mathrm{TP}}\operatorname{IoU}(p,g)}{N_{\mathrm{TP}}},\\
\mathrm{PQ}&=\mathrm{RQ}\times\mathrm{SQ}.
\end{aligned}
\label{eq:instance_evaluation_metrics}
\end{equation}
Equation~\eqref{eq:instance_evaluation_metrics} separates instance recognition from segmentation accuracy. Scores and score differences are expressed as percentages. PQ evaluates the requested component instances. The data-scale analysis additionally uses mask mean average precision (mAP), averaged over IoU thresholds from 0.50 to 0.95, following the threshold convention used in COCO~\citep{lin2014coco} evaluation.

\paragraph{Implementation.}
Training followed the two-stage procedure in Section~\ref{sec:joint-training}. Raster adaptation optimized LoRA parameters while freezing the pretrained weights. Vector training then froze the adapted raster model and optimized primitive alignment and membership prediction. Images were resized and padded to $1008\times1008$ pixels. The reference vector branch used three decoder layers. Training was conducted on eight NVIDIA A100 GPUs.

\FloatBarrier
\subsection{Quantitative Comparisons}
\label{sec:quantitative_results}

\paragraph{Raster recognition across five drawing datasets.}
This comparison tests whether domain adaptation makes a text-conditioned model competitive with a dedicated closed-set instance segmenter, and whether combining drawing sources improves that adaptation. Mask2Former~\citep{cheng2022mask2former}, trained separately on each dataset, provides the closed-set reference. Unadapted SAM~3 measures the effectiveness of pretrained recognition without CAD training. Single-source and multi-source SAMCAD (raster) models use the raster branch to assess adaptation with source-specific and combined supervision.

For text-conditioned methods, evaluation used all category names from the corresponding dataset as prompts. Category-wise predictions were aggregated by image, retaining category labels and consolidating duplicate candidates for the same image and category. All methods were evaluated against the same image-level reference instances. Table~\ref{tab:raster_source_results} lists their training sources.

\begin{table}[!htbp]
\centering
\caption{Raster instance segmentation on five architectural drawing datasets.}
\label{tab:raster_source_results}
\scriptsize
\resizebox{\textwidth}{!}{%
\begin{tabular}{lllccccc}
\toprule
Source & Model & CAD training & PQ/\% & SQ/\% & RQ (F1)/\% & Precision/\% & Recall/\% \\
\midrule
\multirow{4}{*}{ArchCAD}
& SAM~3 & None & 16.4 & 85.6 & 19.1 & 13.8 & 31.3 \\
& Mask2Former & Single-source & 62.5 & 90.1 & 69.4 & 60.3 & 81.8 \\
& SAMCAD (raster) & Single-source & 70.4 & 90.3 & 78.0 & 73.6 & 82.9 \\
& SAMCAD (raster) & Multi-source & 72.8 & 90.9 & 80.1 & 80.8 & 79.5 \\
\midrule
\multirow{4}{*}{FloorPlanCAD}
& SAM~3 & None & 12.0 & 82.7 & 14.5 & 9.7 & 29.1 \\
& Mask2Former & Single-source & 70.7 & 91.7 & 77.2 & 68.9 & 87.6 \\
& SAMCAD (raster) & Single-source & 65.8 & 91.7 & 71.7 & 80.6 & 64.6 \\
& SAMCAD (raster) & Multi-source & 71.9 & 90.8 & 79.2 & 79.5 & 78.8 \\
\midrule
\multirow{4}{*}{CubiCasa5K}
& SAM~3 & None & 4.5 & 76.4 & 5.9 & 3.8 & 13.1 \\
& Mask2Former & Single-source & 44.6 & 83.5 & 53.5 & 44.3 & 67.4 \\
& SAMCAD (raster) & Single-source & 38.6 & 81.7 & 47.2 & 50.5 & 44.4 \\
& SAMCAD (raster) & Multi-source & 44.7 & 84.2 & 53.1 & 52.4 & 53.9 \\
\midrule
\multirow{4}{*}{CVC-FP}
& SAM~3 & None & 22.4 & 83.9 & 26.7 & 30.9 & 23.5 \\
& Mask2Former & Single-source & 66.9 & 85.0 & 78.7 & 82.1 & 75.6 \\
& SAMCAD (raster) & Single-source & 43.8 & 86.9 & 50.4 & 86.6 & 35.5 \\
& SAMCAD (raster) & Multi-source & 67.5 & 85.3 & 79.1 & 88.0 & 71.9 \\
\midrule
\multirow{4}{*}{MLStructFP}
& SAM~3 & None & 13.9 & 87.4 & 15.9 & 9.7 & 44.7 \\
& Mask2Former & Single-source & 65.9 & 88.0 & 74.9 & 74.5 & 75.2 \\
& SAMCAD (raster) & Single-source & 78.7 & 92.2 & 85.4 & 84.6 & 86.2 \\
& SAMCAD (raster) & Multi-source & 81.3 & 93.3 & 87.2 & 91.6 & 83.1 \\
\bottomrule
\end{tabular}
}
\end{table}

Table~\ref{tab:raster_source_results} supports three findings. First, single-source adaptation substantially improved on unadapted SAM~3, with mixed results against Mask2Former: higher PQ on ArchCAD and MLStructFP, but lower PQ elsewhere. Second, multi-source SAMCAD achieved the highest reported PQ across all five datasets, with clear gains over Mask2Former on ArchCAD and MLStructFP and near-parity on the other three. The largest advantage was on MLStructFP, where PQ improved by 15.4\%. Third, multi-source training improved PQ over single-source adaptation on every dataset. CVC-FP benefited most, with recall approximately doubling while matched-mask quality remained similar; FloorPlanCAD and CubiCasa5K likewise benefited mainly through improved instance recovery.

These results support the use of a shared text-conditioned model to learn from multiple drawing sources. Related construction-vision research has examined how multi-domain learning can balance shared knowledge and domain-specific prediction~\citep{kim2025multidomainconstruction}.

\paragraph{Vector-level instance segmentation.}
To assess the benefit of learning primitive membership, we compared SAMCAD with deterministic mask projection, which omits the learned vector branch and selects primitives by thresholding mean mask probabilities sampled along each primitive. Both methods used the same frozen multi-source raster model, candidate instances, filtering, and duplicate consolidation within each dataset. 

Learned membership improved all reported vector metrics on both datasets (Table~\ref{tab:vector_transfer_results}), with the largest PQ gain of 38.8\% on ArchCAD. Higher precision on ArchCAD indicates fewer spurious primitive groups. Gains in RQ and SQ on both datasets show better instance recognition and more accurate primitive membership. With shared raster candidates, these gains reflect better primitive assignment than direct mask projection. This comparison supports learning primitive membership from query-conditioned multimodal features, beyond the geometric correspondence supplied by projected raster masks.

\begin{table}[!htbp]
\centering
\caption{Vector-level instance segmentation with mask projection and learned primitive membership.}
\label{tab:vector_transfer_results}
\normalsize
\setlength{\tabcolsep}{7pt}
\renewcommand{\arraystretch}{1.15}
\begin{tabular}{llrrrrr}
\toprule
Source & Method & PQ/\% & SQ/\% & RQ (F1)/\% & Precision/\% & Recall/\% \\
\midrule
\multirow{2}{*}{ArchCAD}
& Mask projection & 30.9 & 82.4 & 37.5 & 25.7 & 69.8 \\
& SAMCAD & 69.7 & 91.3 & 76.3 & 79.4 & 73.4 \\
\midrule
\multirow{2}{*}{FloorPlanCAD}
& Mask projection & 51.5 & 81.0 & 63.6 & 63.2 & 64.0 \\
& SAMCAD & 62.1 & 86.8 & 71.5 & 73.3 & 69.7 \\
\bottomrule
\end{tabular}
\end{table}

\begin{figure}[!htbp]
\centering
\includegraphics[width=0.80\linewidth]{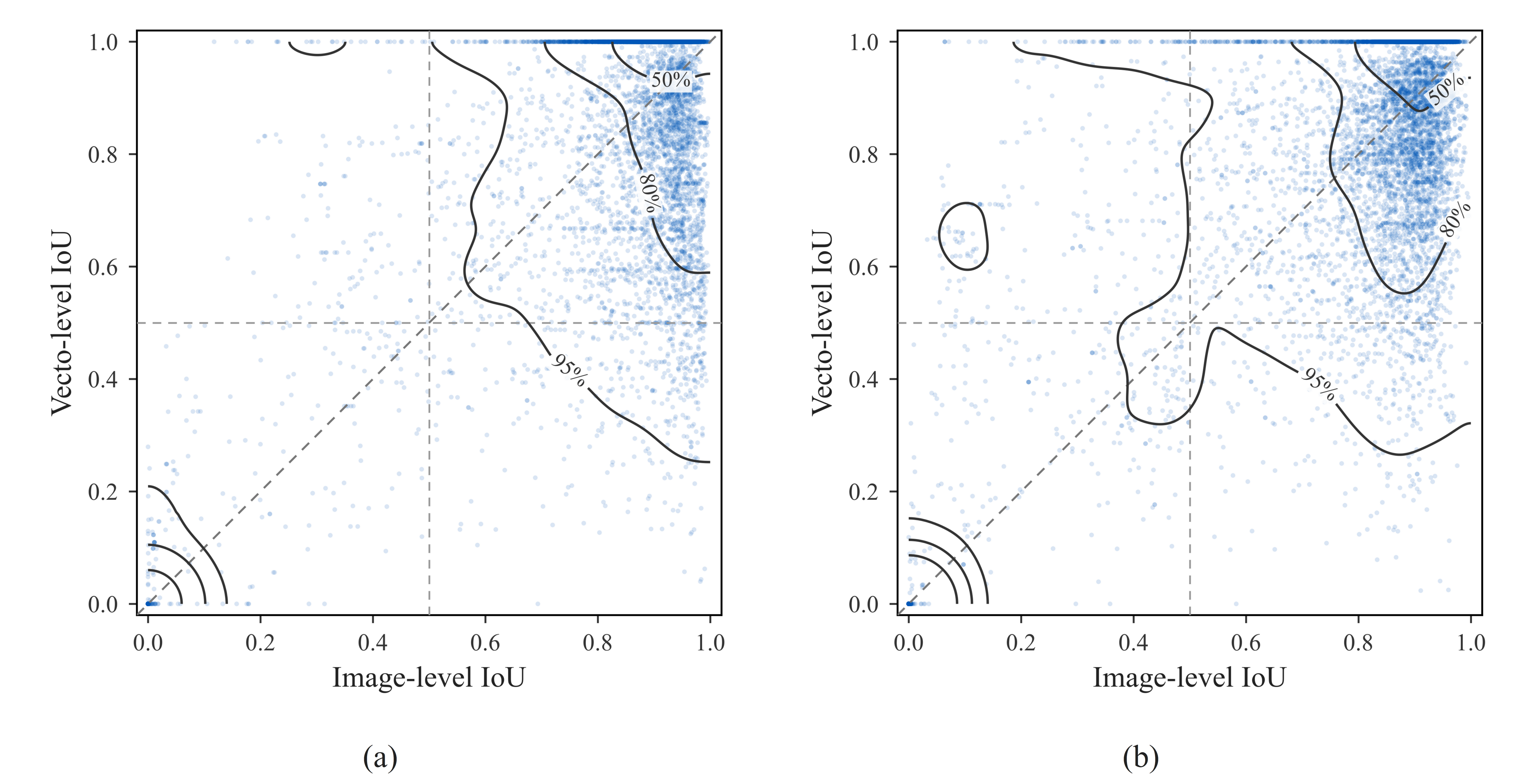}
\caption{Correspondence between image-level and vector-level IoU: (a) ArchCAD; (b) FloorPlanCAD.}
\label{fig:iou_dist}
\end{figure}

\paragraph{Consistency between raster and vector-level segmentation.}
SAMCAD uses a shared instance query to generate corresponding raster and vector-level masks. We therefore compared the two IoUs for each predicted instance query against the same associated reference instance (Fig.~\ref{fig:iou_dist}), including zero-overlap predictions.
Most paired predictions have high IoUs in both representations. Density contours delineate regions containing 50\%, 80\%, and 95\% of the estimated joint distribution. Deviations from the equal-IoU diagonal show differences in segmentation quality for individual instances.

\FloatBarrier
\subsection{Ablation Studies}
\label{sec:ablation-studies}

The ablations examine which training resources and model choices support the two-stage design. Raster ablations address data availability and adaptation capacity; vector ablations address the evidence used to represent primitives and refine instance membership. The final analysis tests sensitivity to alternative prompt wording.

\subsubsection{Scaling with Raster Training Data}
\label{sec:scaling-results}

\begin{figure}[!htbp]
\centering
\includegraphics[width=0.53\linewidth]{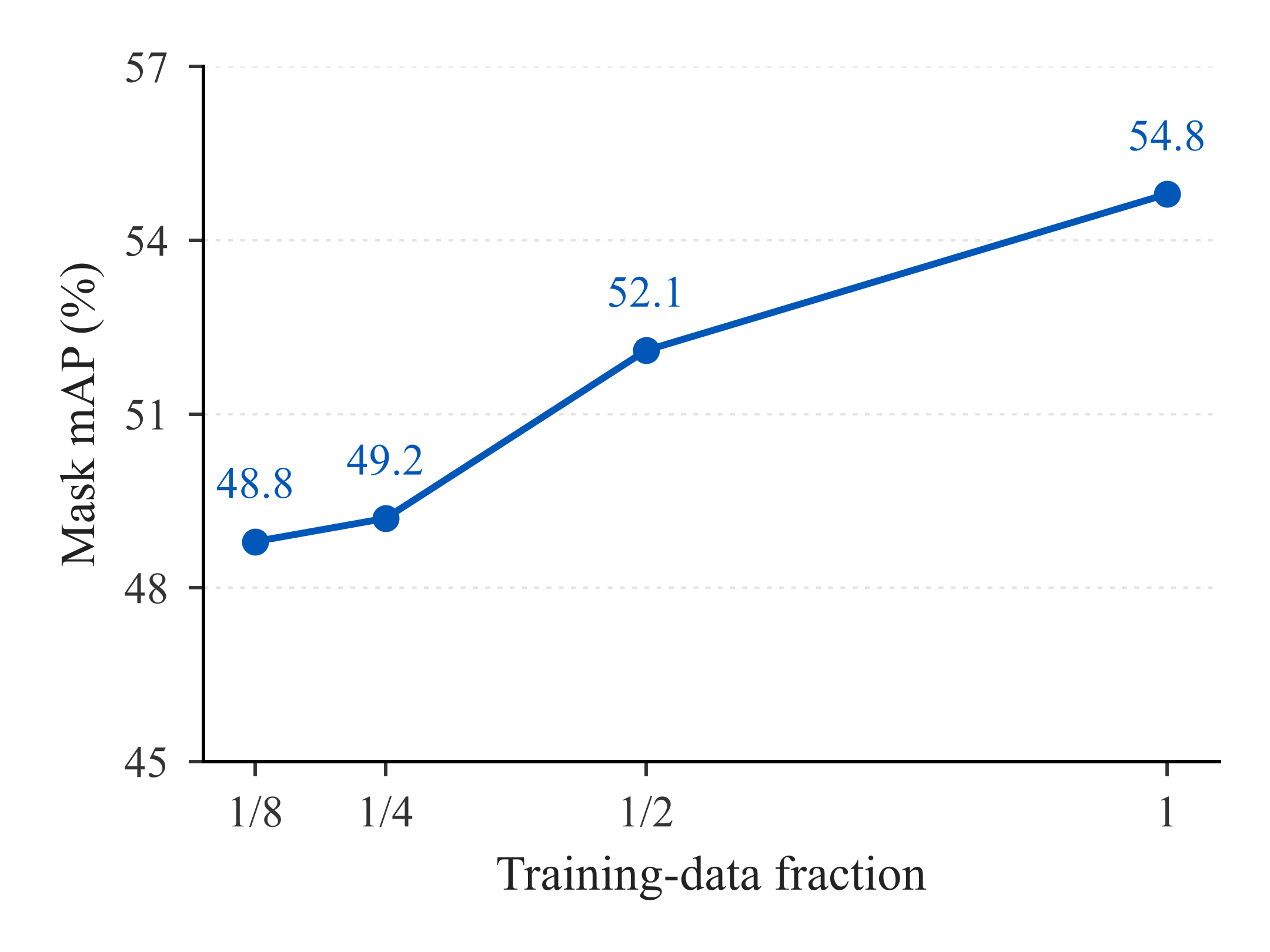}
\caption{Text-guided instance segmentation performance under different training-data scales.}
\label{fig:raster_vector_scaling}
\end{figure}

We evaluated whether additional raster supervision improved recognition using four training fractions from $1/8$ to the full set of 98,227 image--prompt pairs (Fig.~\ref{fig:raster_vector_scaling}). Training scale is measured in supervised image--prompt pairs, with each drawing contributing one pair per annotated category.
Mask mAP increased from 48.8\% at the $1/8$ training fraction to 54.8\% with the full set, a gain of 6.0\% (Fig.~\ref{fig:raster_vector_scaling}).

\subsubsection{Parameter Allocation across Adaptation Locations}
\label{sec:capacity-ablation}
\label{sec:parameter-allocation}

\begin{figure}[!htbp]
\centering
\includegraphics[width=0.84\linewidth]{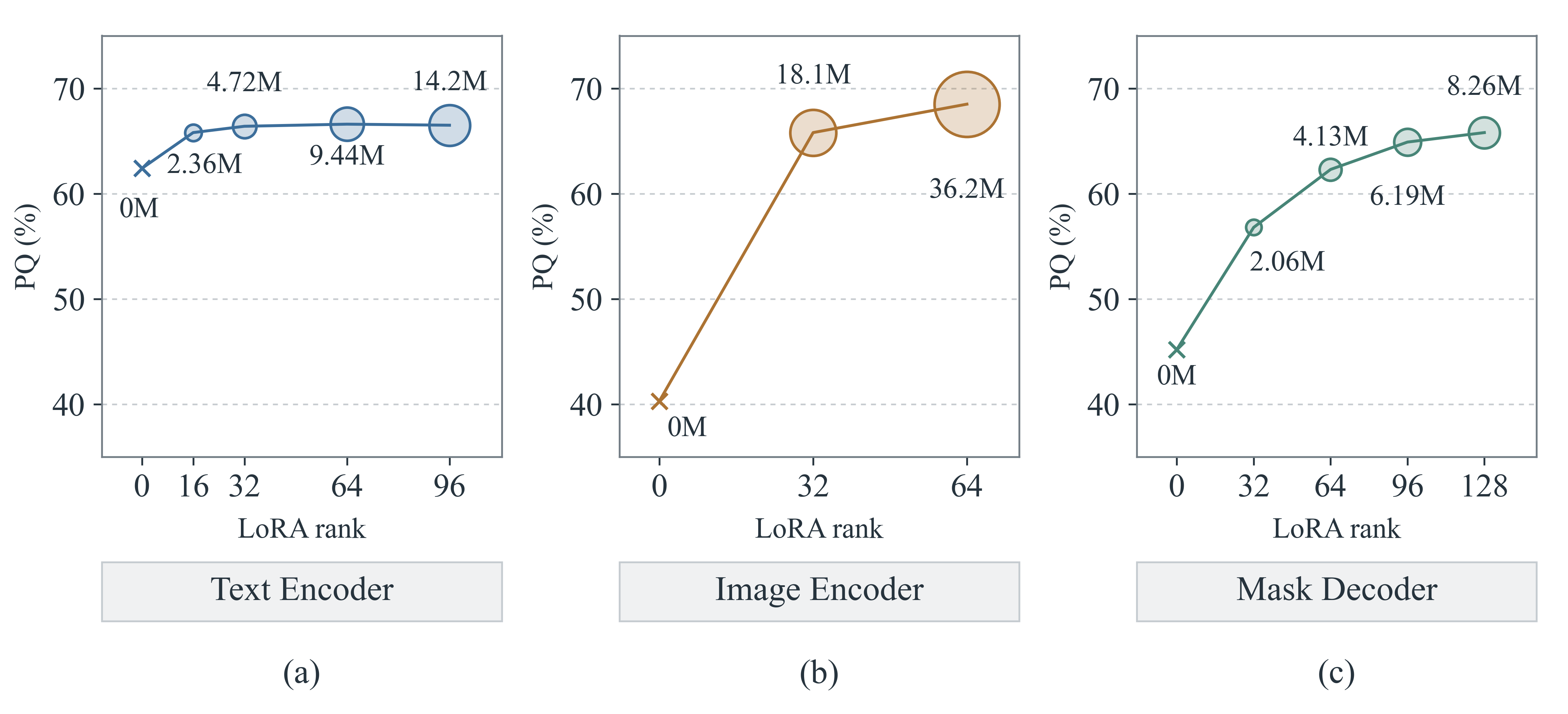}
\caption{Segmentation performance and module parameter counts under module-specific LoRA ranks.}
\label{fig:adaptation_parameter_results}
\end{figure}

We varied LoRA rank in the text encoder, image encoder, and mask decoder to examine where additional adaptation capacity was most beneficial (Fig.~\ref{fig:adaptation_parameter_results}a--c). Rank zero disabled LoRA in the indicated module. Since equal ranks incur different parameter costs across modules, the figure reports both rank and trainable parameter count on shared PQ and bubble-area scales.

The three modules showed distinct saturation patterns. Text adaptation reached a plateau near rank 32, with little benefit from further capacity. Image adaptation produced the largest PQ change across the tested configurations: enabling rank-32 LoRA improved PQ by 25.5\% compared with disabling image LoRA, and a higher rank provided a smaller additional gain. Mask-decoder adaptation also improved PQ throughout the evaluated range, with progressively diminishing returns. These trends favor allocating capacity according to each module's response to adaptation and parameter cost.

\subsubsection{Primitive Sampling in the Vector Branch}
\label{sec:vector-ablation}
\label{sec:sampling-ablation}
This experiment tests whether visual evidence distributed along a CAD entity improves its assignment to an instance. We replaced multi-point feature aggregation with a single sample at the primitive's path midpoint on FloorPlanCAD. Both variants used the same frozen raster model, three-layer vector decoder, loss, training budget, and postprocessing. Geometry descriptors remained unchanged, isolating the contribution of visual-feature sampling.

Multi-point sampling improved both recognition and segmentation quality, increasing vector-level PQ by 3.6\% without adding trainable parameters (Table~\ref{tab:vector_sampling_results}).

\begin{table}[!htbp]
\centering
\caption{Vector-level segmentation with midpoint and multi-point sampling on FloorPlanCAD.}
\label{tab:vector_sampling_results}
\normalsize
\setlength{\tabcolsep}{10pt}
\renewcommand{\arraystretch}{1.15}
\begin{tabular}{lrrr}
\toprule
Visual-feature sampling & PQ/\% & RQ/\% & SQ/\% \\
\midrule
Path midpoint & 55.2 & 65.9 & 83.8 \\
Multi-point aggregation & 58.8 & 68.0 & 86.5 \\
\bottomrule
\end{tabular}
\end{table}

\subsubsection{Vector-Decoder Depth}
\label{sec:decoder-depth-ablation}
\begin{figure}[!htbp]
\centering
\includegraphics[width=0.53\linewidth]{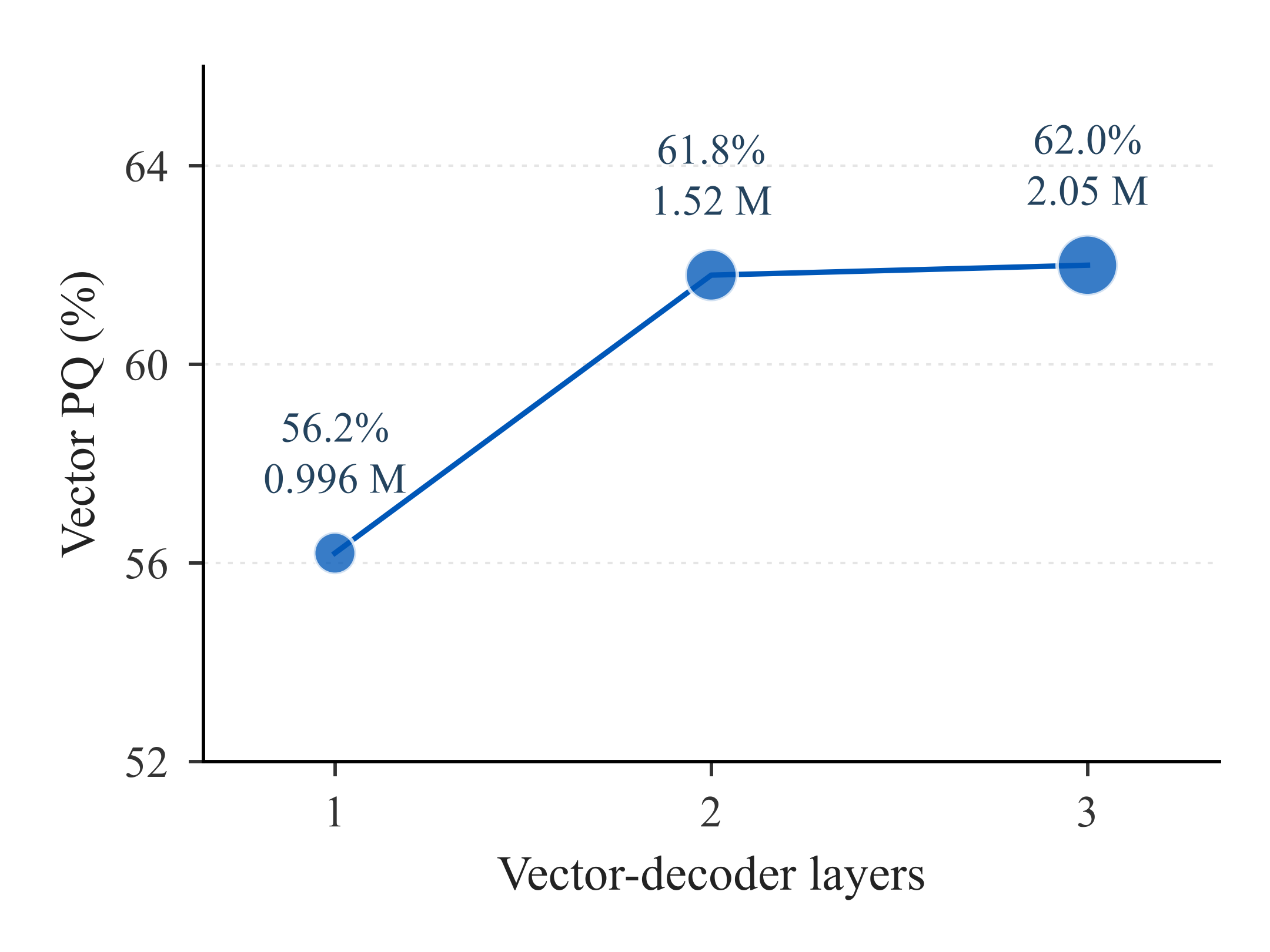}
\caption{Vector-level segmentation performance and parameter count across decoder depths.}
\label{fig:vector_decoder_depth_results}
\end{figure}

This ablation tests whether repeated interaction between instance queries and primitive features improves membership prediction. Figure~\ref{fig:vector_decoder_depth_results} compares one, two, and three independently parameterized decoder layers. The raster checkpoint, primitive representation, sampling, loss, training updates, and inference settings are fixed to isolate query-refinement depth.
Adding a second decoder layer improved vector-level PQ by 5.6\%. A third layer added a similar number of parameters with only a marginal gain, indicating diminishing returns within the tested range. With fixed raster candidates, the deeper decoder improved primitive grouping.

\subsubsection{Semantic Transfer across Text Expressions}
\label{sec:prompt-condition-ablation}
\label{sec:semantic-transfer-ablation}

\begin{figure}[!htbp]
\centering
\includegraphics[width=0.55\linewidth]{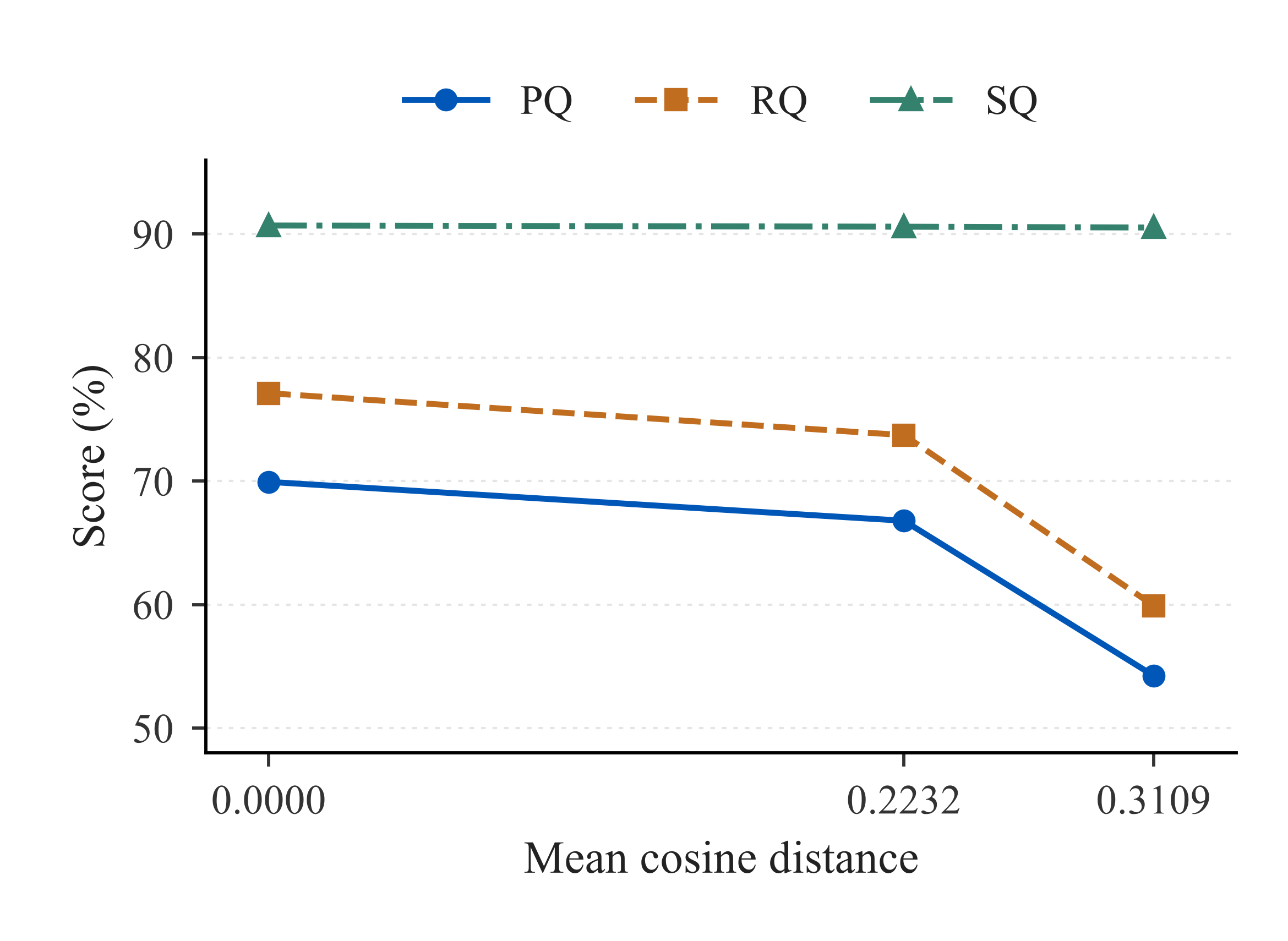}
\caption{Segmentation performance under alternative expressions.}
\label{fig:semantic_transfer_results}
\end{figure}

This experiment tests whether users can retrieve the same component instances with alternative terminology, and identifies which part of segmentation is sensitive to wording. Two fixed replacement sets were applied to 6,000 drawing--category pairs covering 2,832 images and 15,147 reference instances. Model weights, target instances, and inference settings remained fixed. The alternatives include synonyms, contextual descriptions, and terminology paraphrases, so the test evaluates expression transfer.
Prompt substitutions primarily affected instance retrieval (Fig.~\ref{fig:semantic_transfer_results}). PQ and RQ declined together, whereas SQ remained near 90.6\%. The effect depended strongly on the replacement set: one caused a modest reduction, while the other reduced PQ by 15.7\%.

The larger performance decline was associated with a greater mean cosine distance from the canonical expressions. We computed this distance using end-of-text representations from the adapted encoder, weighted by each prompt's frequency in the evaluated drawing--category pairs.

\clearpage
\noindent\begin{minipage}[t]{\linewidth}
\subsection{Qualitative Analysis}
\label{sec:qualitative-results}

\paragraph{Text-guided raster instance segmentation.}
Figure~\ref{fig:qualitative_raster} compares reference masks with SAMCAD predictions across all five datasets, covering furniture, openings, walls, and stairs. Across both fine-line CAD renderings and floor plans with thick wall strokes, the predictions generally preserve component locations and overall shapes while separating repeated instances. Openings with different symbol conventions and elongated walls amid construction annotations illustrate this behavior under varied drawing conditions.

\par\medskip
\begingroup
\captionsetup{type=figure}
\centering
\includegraphics[width=\linewidth,height=0.82\textheight,keepaspectratio]{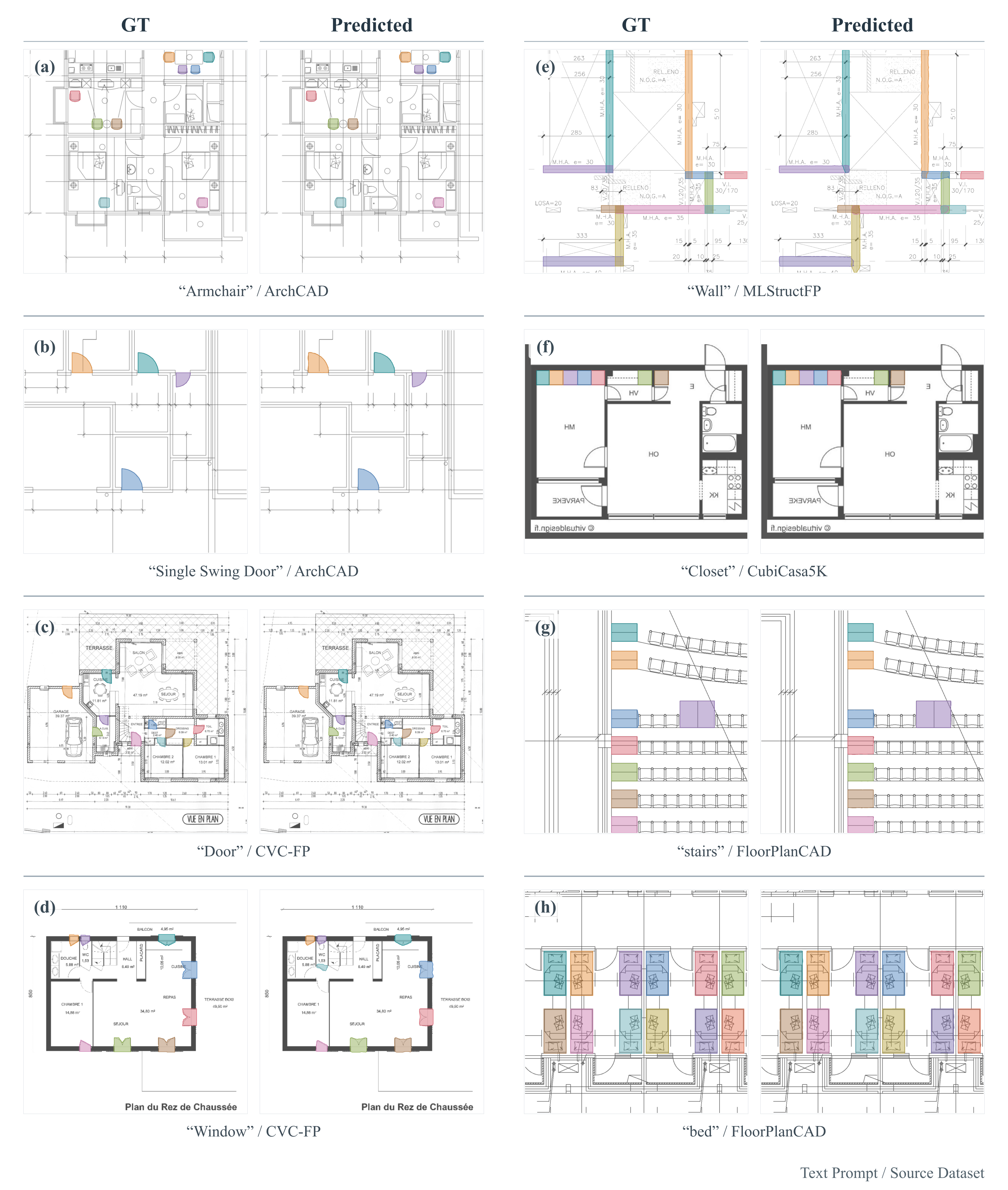}
\caption{Representative examples of text-guided image-level segmentation across five drawing datasets.}
\label{fig:qualitative_raster}
\endgroup
\end{minipage}\par

\noindent\begin{minipage}[t]{\linewidth}
\paragraph{From raster instances to native CAD entities.}
Figure~\ref{fig:qualitative_cad_application} shows how raster localization translates into groups of original CAD entities for the same regions and prompts. The vector predictions generally preserve instance separation across components composed of straight segments, curved symbols, or combinations of both, despite surrounding wall and interior linework. The outputs expose each component's primitives and retain the supplied CAD geometry for subsequent selection.

\par\medskip
\begingroup
\captionsetup{type=figure}
\centering
\includegraphics[width=\linewidth,height=0.82\textheight,keepaspectratio]{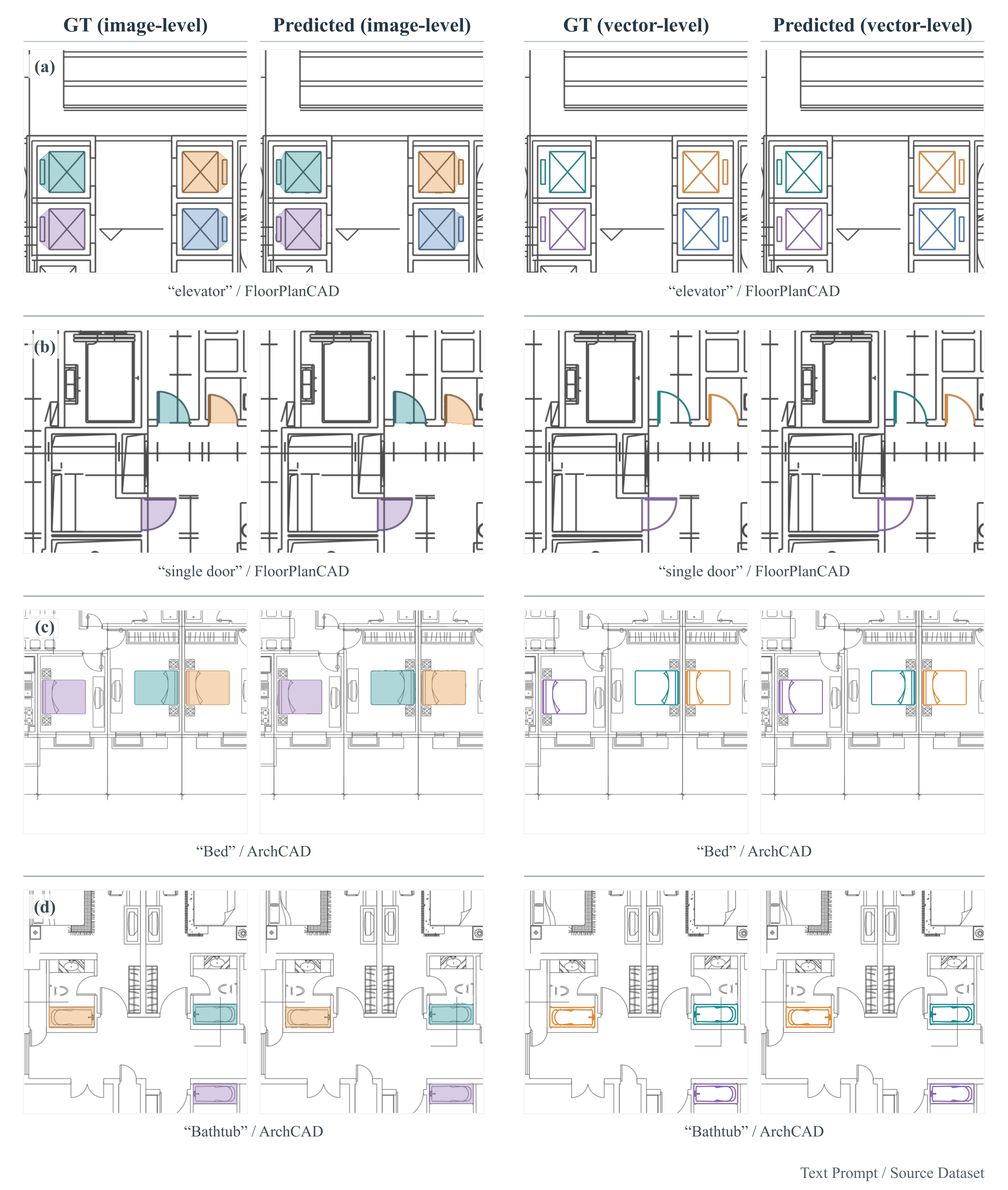}
\caption{Representative examples of image-level and vector-level segmentation for text-specified instances.}
\label{fig:qualitative_cad_application}
\endgroup
\end{minipage}\par

\noindent\begin{minipage}[t]{\linewidth}
\subsection{Application: Supporting Multimodal Engineering Drawing Tasks}
\label{sec:llm-cad-application}

We integrate SAMCAD as a perception tool into an LLM-agent workflow for multimodal engineering drawing tasks. Its text interface allows the agent to request components and obtain instance-level evidence from a drawing to support subsequent reasoning and question answering. We use Qwen-7B~\citep{bai2023qwen} as the LLM with a simple prompt template containing the engineering question and instructions for invoking SAMCAD. The agent generates component text prompts, calls the model, and uses the returned instance information to formulate its response.

\paragraph{Component counting}
Figure~\ref{fig:llm-cad-workflow} illustrates this integration on four door and window counting questions from AECVBench~\citep{kondratenko2026aecvbench}. The agent queries SAMCAD and uses the predicted instance masks and structured object information to answer with visual evidence. The reported quantities agree with the reference counts in all four cases, while the masks make the recognition results available for review.

\par\medskip
\begingroup
\captionsetup{type=figure}
\centering
\includegraphics[width=\linewidth,height=0.73\textheight,keepaspectratio]{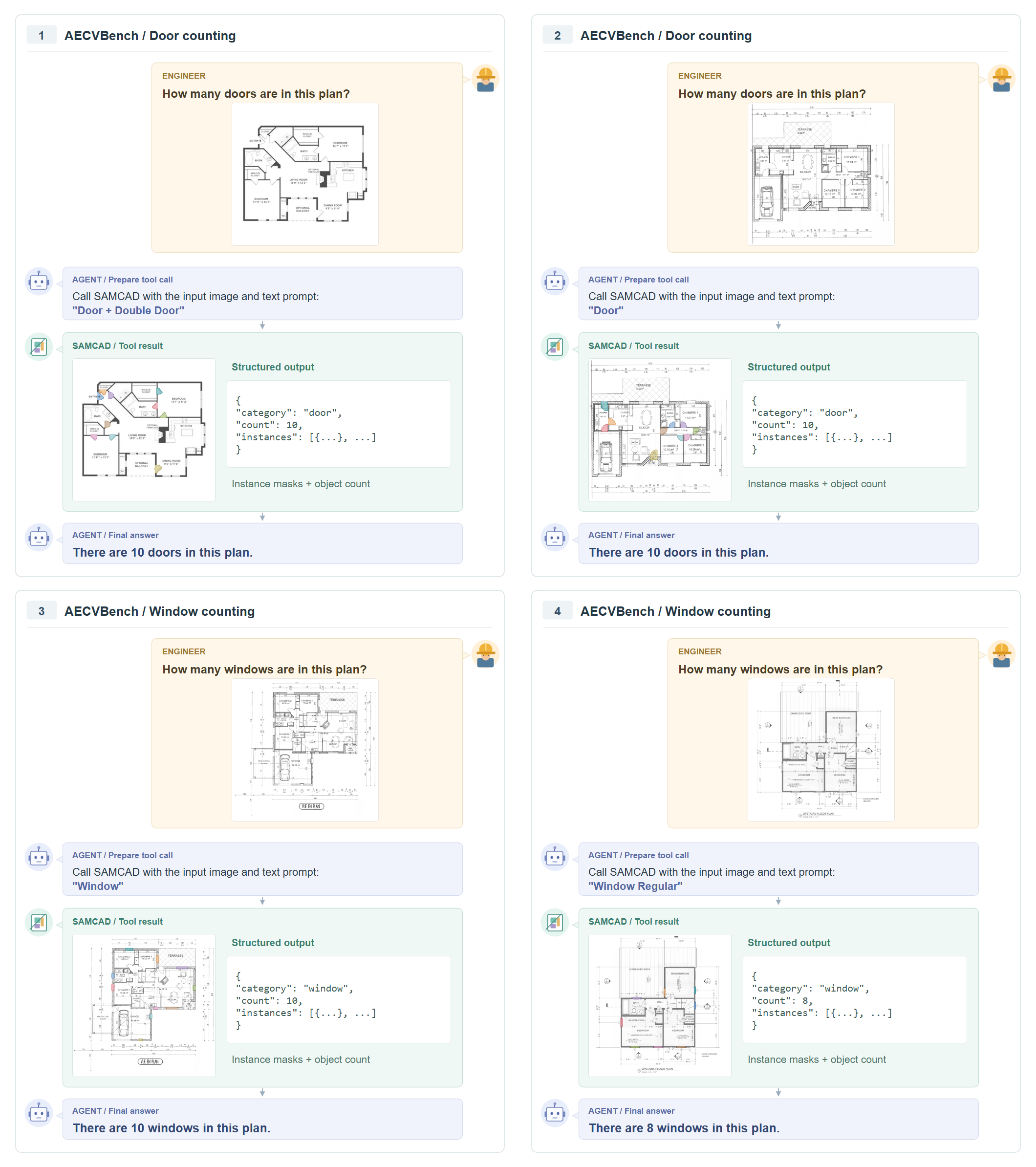}
\caption{SAMCAD-assisted LLM-agent workflow for engineering drawing tasks.}
\label{fig:llm-cad-workflow}
\endgroup
\end{minipage}\par

\noindent\begin{minipage}[t]{\linewidth}
\paragraph{Vector-level selection and geometry editing}
Figure~\ref{fig:llm-cad-vector-editing} illustrates two vector-editing workflows on ArchCAD examples: reversing a double door's opening direction and resizing three concrete columns. Instance groups expose the original CAD entities for targeted geometric operations while preserving unselected geometry. Using annotated instance groups and deterministic edits, these examples illustrate how vector-level component selection can connect an engineering request to an editable drawing.

\par\medskip
\begingroup
\captionsetup{type=figure}
\centering
\includegraphics[width=\linewidth,keepaspectratio]{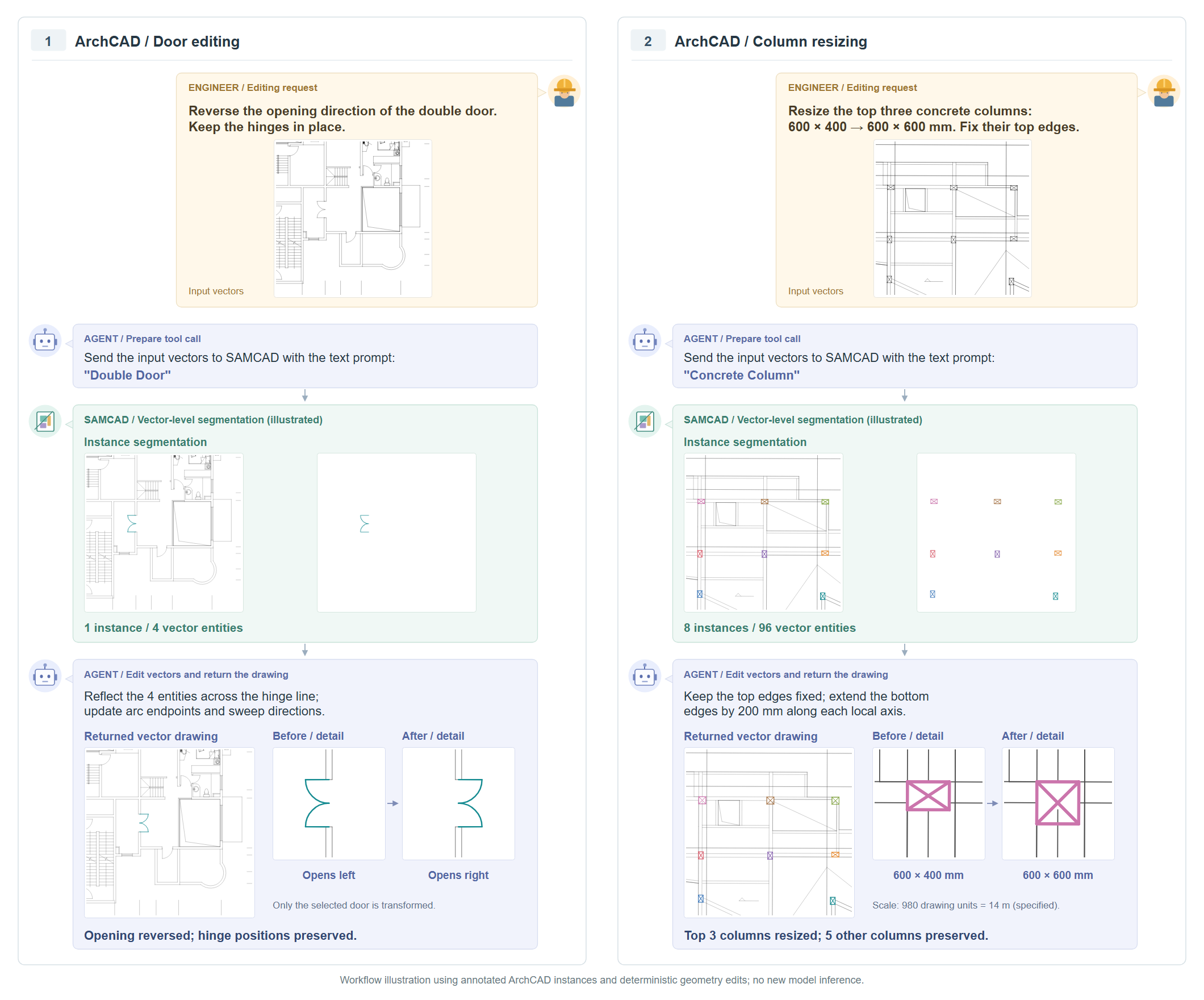}
\caption{Illustrated SAMCAD-assisted LLM-agent workflow for vector-level CAD editing.}
\label{fig:llm-cad-vector-editing}
\endgroup
\end{minipage}\par

% !TEX root = ../main_arxiv.tex
\section{Conclusion}
\label{sec:conclusion}

We proposed SAMCAD, a text-conditioned framework for recognizing component instances in architectural CAD drawings across raster and vector modalities.
A multi-source training scheme was developed to learn domain-specific recognition through low-rank adaptation of SAM~3 across drawing datasets using a shared image--prompt interface. This accommodates different category vocabularies and task-specific component requirements without requiring a spatial prompt for each instance.
We designed a vector recognition transfer method that combines sampled visual features with primitive geometry through feature alignment. A query-guided vector decoder was developed to predict primitive membership using instance queries shared with the image-level decoder. The resulting instance groups retain original CAD entity identifiers and supplied geometry, allowing recognized components to be selected, inspected, and edited in the original drawing.
Across five architectural drawing datasets, multi-source adaptation improves raster PQ by 2.4--23.7\% over single-source adaptation. With identical raster candidates, learned primitive membership improves vector PQ over deterministic mask projection by 38.8\% on ArchCAD and 10.6\% on FloorPlanCAD. These results support combining multi-source raster recognition with supervised native-entity grouping. The application study uses SAMCAD as a perception tool in an LLM-agent workflow. Its text interface turns engineering requests into component queries, and the examples illustrate how instance outputs support question answering and targeted drawing edits.

The current evaluation has several limitations. First, the available training and evaluation data primarily cover architectural plan-view drawings. Transfer to mechanical, electrical, and plumbing drawings, as well as elevations, sections, and construction details, has not been systematically assessed.
Second, the current interface targets component names and short descriptive phrases. It does not explicitly model the spatial relationships or multi-step reasoning required by more complex engineering requests, and variations in engineering terminology can affect retrieval accuracy.
Third, although raster supervision supports adaptation across sources, learning primitive membership still requires accurate primitive-level instance annotations. Only a subset of the drawing sources provides these annotations, limiting vector supervision and evidence of transfer to other drawing conventions.

Future work can address these limitations through broader drawing coverage, more expressive requests, and reduced annotation requirements. Expanding engineering drawing collections and systematically scaling model capacity could extend recognition capabilities to additional disciplines and drawing types. Evaluation on held-out sources and categories would help establish the scope of this transfer.
Vision--language models could decompose complex requests into component text prompts and spatial or functional conditions. Checking these conditions against drawing evidence and retrieved primitives could support reasoning over engineering content.
For vector supervision, weakly supervised and self-supervised vector learning could exploit geometric relationships and raster--vector correspondence to reduce dependence on exhaustive primitive-membership labels. Combining these objectives with selective expert verification could support expansion to drawing sources with limited vector annotations.

\FloatBarrier
\section*{CRediT authorship contribution statement}
Zhengjie Liu: Conceptualization; Methodology; Software; Data curation; Investigation; Formal analysis; Visualization; Writing -- original draft.
Jianing Zhang: Software; Data curation; Investigation; Visualization.
Li Wang: Data curation; Investigation; Visualization.
Jie Wang: Data curation.
Tianxiao Cheng: Data curation.
Ruifeng Luo: Writing -- review \& editing; Resources; Project administration; Funding acquisition.
Xianzhong Zhao: Writing -- review \& editing; Resources; Supervision; Project administration; Funding acquisition.

\section*{Funding}
This work was supported by the Shanghai Municipal Commission of Economy and
Informatization through the Shanghai Pilot Base for Cross-Industry Vector and
Multimodal AI Based on Drawing--Model Fusion, led by Arcplus Group
(project no. 2026-GZL-RGZN-01019). The funder had no role in study design,
data collection, analysis or interpretation, manuscript preparation, or the
decision to submit for publication.

\section*{Data availability}
All datasets used in this study are publicly available from their respective repositories, as cited in the manuscript. The code will be made available by the corresponding author upon request.

\section*{Declaration of Generative AI and AI-Assisted Technologies in the Manuscript Preparation Process}
The authors used OpenAI Codex to assist with language editing and improve the readability of the manuscript. The authors checked and revised the suggested edits and remain responsible for the final content.

\begingroup
\raggedright
\IfFileExists{reference.bib}{%
  \bibliographystyle{samcad-num-doi}
  \bibliography{reference}
}{%

}
\endgroup

\end{document}